\pdfoutput=1
\documentclass[runningheads]{llncs}
\usepackage[T1]{fontenc}
\usepackage{newtxtext}
\usepackage[varvw]{newtxmath}
\usepackage{graphicx}
\usepackage{booktabs}
\usepackage{microtype}
\usepackage{multirow}
\usepackage{pgfplots}
\usepackage{orcidlink}
\usepackage{marvosym}
\usepackage{array}
\usepackage{fontawesome5}
\AtBeginDocument{\def\doi#1{https://doi.org/\detokenize{#1}}\def\url#1{#1}}
\hypersetup{hidelinks}
\pgfplotsset{compat=1.17}
\usetikzlibrary{positioning,arrows.meta,fit,backgrounds,calc}
\definecolor{tcol}{HTML}{8A4B9C}\definecolor{tsoft}{HTML}{F2E7F5}
\definecolor{scol}{HTML}{A86A12}\definecolor{ssoft}{HTML}{F7ECD9}
\definecolor{rcol}{HTML}{2F6F8F}\definecolor{rsoft}{HTML}{E1EEF4}
\makeatletter\def\@fnsymbol#1{\ensuremath{\ifcase#1\or{}^{\star}\or{\star\star}\or
   {\star\star\star}\or\dagger\or\ddagger\else\@ctrerr\fi}}\makeatother

\begin{document}
\title{Yachachiq--Yachakuq: Teacher--Student Transfer and\\ Candidate Reranking for Puno Quechua ASR}
\titlerunning{Yachachiq--Yachakuq for Puno Quechua ASR}
\author{Arturo Oncevay\,(\raisebox{-.1ex}{\Letter})\,\orcidlink{0000-0001-7675-6208}\thanks{After the first author, authors are listed in alphabetical order.} \and
Aaron Arana\,\orcidlink{0009-0002-2833-0936} \and Flavio Corvetto\,\orcidlink{0009-0004-6284-8194} \and
Jafeth Cuyo\,\orcidlink{0009-0002-5588-0300} \and\\ Daniel Malca\,\orcidlink{0009-0002-5766-8960} \and
Pool Pocco\,\orcidlink{0009-0006-7265-8890} \and Eliezer Villarreal\,\orcidlink{0009-0001-9535-4025} \and
Juan Zavala\,\orcidlink{0009-0005-3480-7106}}
\authorrunning{A. Oncevay et al.}
\institute{Chana Station for Language Sciences and Interculturality\\
Pontificia Universidad Católica del Perú (PUCP), Lima, Perú\\
\email{arturo.oncevay@pucp.edu.pe}}
\maketitle

\begin{abstract}
We describe the Chana (PUCP) submissions to the Puno Quechua ASR shared task at SIMBig 2026. A LoRA-adapted 7B
LLM-ASR teacher (\emph{yachachiq}), trained on gold transcripts, labels extra audio and distils token-level knowledge
into a 300M-encoder LLM-ASR student (\emph{yachakuq}). We submit three systems defined by inference memory and speed, from a
Chana-S that fits an 8\,GB consumer GPU to a Chana-L that needs one 24\,GB GPU, and in every class we pool candidate transcripts from several models and
pick one with a pairwise reranker that uses word, character and subword Quechua language models with Puno dialect markers. Because training prompts are read by many speakers, we select all systems on
held-out sentences and speakers rather than on seen prompts. On held-out data, distillation improves the student by
2.3 WER points on unseen scripted speech over same-data cross-entropy models, and reranking gains a further
0.9--1.6 points over majority voting in every class. On the official test, Chana-L, Chana-M and Chana-S reach
11.93, 12.11 and 13.73 WER, ranking first, second and fourth, against 18.81 for the strongest organiser baseline. %
Each class still leaves 4--5 WER points of
oracle headroom, making candidate selection the most promising direction for future work.{\renewcommand{\thefootnote}{\raisebox{0.35ex}{\scalebox{0.7}{\faGlobe}}}\footnotetext{Project page: \href{https://aoncevay.github.io/yachachiq-yachakuq/}{https://aoncevay.github.io/yachachiq-yachakuq/}}}
\end{abstract}

\section{Introduction}
Puno (Collao) Quechua is spoken by about 474,000 people, mainly in the Puno region of southern
Peru~\cite{HuamanHHQ25}, yet has few public speech resources~\cite{cardenas2018siminchik,zevallos2022huqariq,HuamanHHQ25}. The shared task provides scripted and spontaneous Common Voice recordings with a curated official spelling,
and scores scripted and spontaneous test speech~\cite{sharedtask2026}.

Two tensions shape our work. First, the strongest open models (7B LLM-ASR) are too large for the hardware available
in the region. Second, the training prompts are read many times by many speakers: models memorise them, and scores on
seen sentences overstate quality. The official test confirms this concern: it has new speakers and almost only new
sentences (Section~\ref{sec:data}).

\begin{figure*}[t]
\centering
\resizebox{\textwidth}{!}{%
\begin{tikzpicture}[font=\small, node distance=3mm and 3.5mm,
  box/.style={draw, rounded corners=2pt, align=center, inner sep=3pt, minimum height=10mm},
  data/.style={box, fill=gray!8, draw=gray!60},
  teach/.style={box, fill=tsoft, draw=tcol, thick},
  stud/.style={box, fill=ssoft, draw=scol, thick},
  rr/.style={box, fill=rsoft, draw=rcol, thick},
  pool/.style={draw, rounded corners=2pt, align=center, minimum width=27mm, minimum height=6mm, inner sep=1.5pt},
  arr/.style={-{Stealth[length=2mm]}, thick, draw=black!70}]
\node[data] (gold) {Gold\\30.8\,h};
\node[data, below=of gold] (silver) {Unlabelled /\\silver 20\,h};
\node[teach, right=of gold] (teacher) {\textbf{Yachachiq} (teacher)\\LLM-ASR 7B + LoRA};
\node[teach, right=of silver] (label) {labels + drop10\\token distributions};
\coordinate (bus) at ($(label.east)+(4mm,0)$);
\node[stud, right=9mm of teacher.east, anchor=west] (student) {\textbf{Yachakuq} (student)\\LLM-ASR 300M, KD};
\node[stud, right=9mm of label.east, anchor=west, opacity=0.55, text opacity=1, font=\footnotesize] (others) {other students: LLM-1B (KD),\\CTC, XLS-R, Whisper ($\le$1B)};
\node[pool, right=10mm of others.east, anchor=west, yshift=3.5mm] (poolM) {\textbf{M}: S + other students};
\node[pool] (poolS) at (student -| poolM) {\textbf{S}: student};
\node[pool, below=1mm of poolM] (poolL) {\textbf{L}: M + teacher (7B)};
\begin{scope}[on background layer]\node[draw=gray!50, dashed, rounded corners, fit=(poolS)(poolM)(poolL), inner sep=2pt, label={[font=\scriptsize]above:candidate pools}] (pools) {};\end{scope}
\node[rr, right=6mm of pools] (rerank) {\textbf{Pairwise}\\\textbf{reranker}};
\node[box, right=5mm of rerank, fill=gray!8] (out) {Chana-S\\Chana-M\\Chana-L};
\draw[arr] (gold) -- (teacher);
\draw[arr] (silver) -- (label);
\draw[arr] (teacher) -- (label);
\draw[thick, draw=black!70] (label.east) -- (bus);
\draw[thick, draw=black!70] (teacher.east) -| (bus);
\draw[arr] (bus) |- (student.west);
\draw[arr] (bus) -- (others.west);
\draw[arr] (student) -- (poolS);
\draw[arr] (others.east) -- (others.east -| poolM.west);
\draw[arr] (pools) -- (rerank);
\draw[arr] (rerank) -- (out);
\end{tikzpicture}}
\caption{Our pipeline. A gold-only 7B teacher labels and filters extra audio and provides token distributions for
distilling a 300M-encoder student (Chana-S). Other students trained on the same labels join the medium pool, and the
teacher itself joins the large pool. Per memory class, a pairwise reranker picks one transcript from the pool.}\label{fig:pipeline}
\end{figure*}
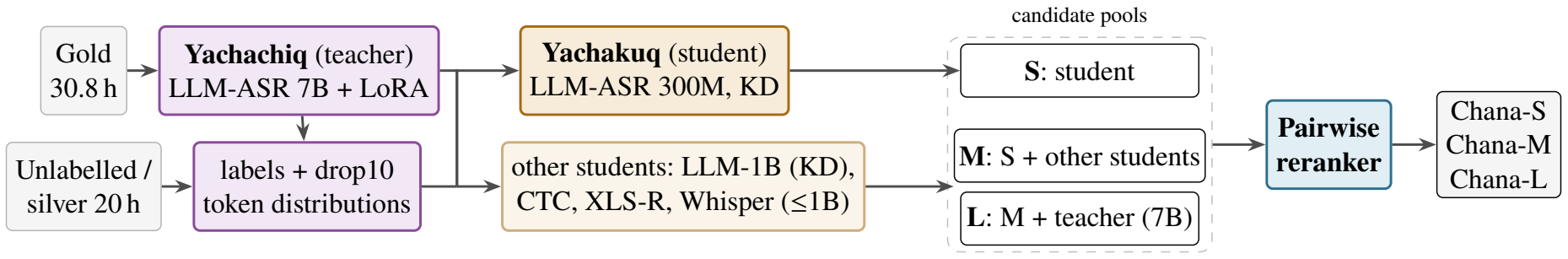

Our pipeline is a teacher--student one (Figure~\ref{fig:pipeline}). A gold-only 7B teacher labels and filters extra audio, a small LLM-ASR student
learns from the teacher's token distributions, and in each memory class we rerank a pool of candidates from several
models. Our contributions are:
(1) a held-out-sentence selection protocol, supported by an analysis of the official test set, and system classes
defined by inference memory and speed (Sections~\ref{sec:data}--\ref{sec:classes});
(2) token-level distillation that transfers most of the teacher's spontaneous-speech skill into a 3.7\,GB model (Sections~\ref{sec:student} and~\ref{sec:results});
(3) per-class candidate pooling with a pairwise reranker that uses word, character and subword (stem and suffix) Quechua language models, with an oracle analysis of the headroom left (Sections~\ref{sec:method-pools} and~\ref{sec:results}); 
and 
(4) the inference memory and decoding time of every system (Section~\ref{sec:results}).

\section{Background and Related Work}
\noindent\textbf{Quechua speech.} Earlier Quechua ASR work used the Siminchik radio corpus~\cite{cardenas2018siminchik} and
Huqariq~\cite{zevallos2022huqariq}. Shared tasks have covered Quechua text in AmericasNLP machine translation~\cite{mager2021americasnlp}
and Southern Quechua in IWSLT speech translation~\cite{agarwal2023iwslt}, but not Puno speech. Common Voice~\cite{ardila2020commonvoice} added several Quechua varieties, and Puno Quechua now has a dedicated corpus
and benchmark~\cite{HuamanHHQ25,huaman-etal-2026-building}. %

\noindent\textbf{Methods we build on.} Massively multilingual models (MMS~\cite{pratap2024mms}, XLS-R~\cite{babu2022xlsr},
Whisper~\cite{radford2023whisper}, and omniASR~\cite{omnilingual2025} with CTC and LLM-ASR families) give strong
starting points that LoRA~\cite{hu2022lora} can adapt. Pseudo-labelling with teacher filtering is standard for
low-resource ASR~\cite{park2020noisystudent,xu2020iterative}, as is distillation, token-level with soft
targets~\cite{hinton2015distilling} or sequence-level~\cite{kim2016sequence}. System combination ranges from
ROVER~\cite{fiscus1997rover} and minimum-Bayes-risk selection~\cite{goel2000mbr} to pairwise
reranking~\cite{burges2005ranknet}, and quality estimation predicts a hypothesis's error without a
reference~\cite{negri2014qe}.

\section{Task and Data}\label{sec:data}
\noindent\textbf{Data.} The data are the Common Voice Puno Quechua releases (Scripted 27.0, Spontaneous 5.0), 
from a community campaign~\cite{HuamanHHQ25,huaman-etal-2026-building,sharedtask2026}.
The training set has 30.8\,h of gold speech (25.9\,h scripted from 35 speakers, 4.9\,h spontaneous) and 20.0\,h of
spontaneous silver (zero-shot omniASR-LLM-7B transcripts). All WER and CER follow the organisers' official scoring: references and hypotheses are mapped to the curated
character set (lowercase a--z, \emph{ñ} and the ejective apostrophe, with no accents or hyphens) before scoring. We test differences with paired bootstrap resampling~\cite{koehn2004bootstrap}. 

\noindent\textbf{Our splits.} We do not use the Common Voice dev/test splits or those of the organisers' repository: in
Common Voice, dev and test scripted clips read the same prompts as train, most dev/test spontaneous clips are silver,
and the released baseline checkpoints~\cite{huaman-etal-2026-building,CordovaWZCMH26} had seen many of them. We re-split the pooled data (Table~\ref{tab:data}) with
three rules. (i) Dev and test speakers are disjoint from train and from each other. (ii) 150 scripted sentences are
held out \emph{entirely}: every recording of them leaves train. Recordings by dev/test speakers become the
\emph{unseen} part of dev and test scripted, while recordings by train speakers form a \emph{held-out} set. (iii) Dev and
test spontaneous use gold clips only. From the held-out set we build \texttt{dev\_newsent}: 731 recordings of 74
sentences that occur in neither train nor test. Its speakers are seen in training, so it isolates sentence
memorisation, while unseen dev scripted (new speakers, new sentences) and dev spontaneous complement it. Systems are
selected on the mean of these three, with one look at our test per system. We also fix 6 gold transcripts
where a build bug split words or dropped hyphens.

\noindent\textbf{The official test.} The official test (659 clips, 0.99\,h; 438 scripted, 221 spontaneous; details
in~\cite{sharedtask2026}) was released without references, so we profiled it against our data. By speaker embedding,
none of its clips matches any of our 187 speakers (median best-match cosine 0.54, below the 0.66 typical of the
nearest \emph{different} speaker among our own clips), and 95\% of its scripted sentences are new. It thus measures
new speakers on new sentences, which is the regime our selection protocol targets.

\begin{table}[t]
\caption{Data splits. Silver = spontaneous clips with model transcripts. Unseen = sentences not in
train, read by speakers not in train. Newsent = sentences not in train or test, read by train speakers. Held-out =
recordings of the 150 held-out sentences by train speakers.}\label{tab:data}
\centering\small
\begin{tabular}{lrrr@{\hspace{1.2em}}l}
\toprule
Split & Clips & Hours & Speakers & Use \\
\midrule
Train gold scripted & 19\,427 & 25.9 & 35 & teacher, students \\
Train gold spontaneous & 1\,065 & 4.9 & 46 & teacher, students \\
Train silver spontaneous & 4\,573 & 20.0 & 54 & students \\
Held-out scripted & 1\,443 & 1.9 & 35 & teacher (final) \\
Dev scripted (unseen) & 948 (124) & 1.4 & 21 & selection \\
Dev newsent (ours) & 731 & 1.0 & 34 & selection \\
Dev spontaneous & 110 & 0.6 & 12 & selection \\
Test scripted (unseen) & 909 (96) & 1.4 & 21 & one look \\
Test spontaneous & 197 & 0.9 & 10 & one look \\
Official test & 659 & 1.0 & -- & submission \\
\bottomrule
\end{tabular}
\end{table}

\section{System Classes}\label{sec:classes}
Classes are defined by peak GPU memory and decoding time at inference (Table~\ref{tab:systems}). Chana-S decodes with a
single small model (peak 3.7\,GB greedy, real-time factor 0.05). As submitted, it also rescores that model's
candidates with three distilled LLM-300M students, run one after another, and picks one with the reranker (on CPU),
which raises the peak to 6.5\,GB, still within a consumer 8\,GB GPU. Chana-M pools several small and 1B
models. Run one after another, its largest member needs 7.8\,GB (LLM-1B with beam 8), so it runs on the same
hardware as S but decodes several times slower. Chana-L adds the 7B and needs one 24\,GB GPU. Memory, not parameter
count, decides where a system runs: the ``300M'' LLM-ASR student has 1.63B parameters. Peak memory is
\texttt{max\_memory\_allocated} at batch 1 on the longest test clip, and Figure~\ref{fig:headroom}c gives times.

\begin{table}[t]
\caption{What each submitted system runs. LM = $n$-gram LMs and dialect markers (Sec.~\ref{sec:method-pools}).}\label{tab:systems}
\centering\small
\begin{tabular}{l>{\raggedright\arraybackslash}p{5.2cm}>{\raggedright\arraybackslash}p{3.1cm}r}
\toprule
System & Candidates (GPU, one model at a time) & Reranker features & Peak GB \\
\midrule
Chana-S & KD LLM-300M student (16 decodes) & 3 students' rescores, LM & 6.5 \\
Chana-M & S + 2 KD LLM-300M, KD LLM-1B, CTC-300M/1B, XLS-R-300M/1B, Whisper-small/turbo & as S & 7.8 \\
Chana-L & M + 7B teacher, 7B-start (16 decodes) & as S & $\le$24 \\
\bottomrule
\end{tabular}
\end{table}

\section{Method}
\subsection{Teacher (Chana-L): LoRA on a 7B LLM-ASR}\label{sec:teacher}
We adapt omniASR-LLM-7B~\cite{omnilingual2025} with LoRA (rank 16, $\alpha=32$) on the speech encoder and the Puno language code (\texttt{qxp\_Latn}), in two stages: a first stage on gold plus
teacher-labelled audio, then a gold-only stage on gold, gold segments and held-out recordings, with scripted prompts
down-weighted to 0.3, a learning rate of $2.5\times10^{-5}$, 180\,s of audio per step and a fixed 500 steps, without checkpoint selection.
Adding silver data did not help the teacher on unseen or spontaneous dev, nor did any post-training we tried
(continued training, augmentation, minimum-WER training): every continuation of the final recipe was about 0.3 WER
worse. Retraining from the same start reproduces the model (test unseen 10.47$\to$10.47, spontaneous 6.85$\to$6.89). The final stage also trains on our held-out recordings,
which read the unseen dev and test prompts (by other speakers), so Chana-L uses the checkpoint before that stage
(7B-start).

\subsection{Teacher labelling and filtering}
The teacher transcribes extra audio. We drop the 10\% of clips on which it disagrees most with an independent CTC
model (drop10). Filters that combine models from different families were better at ranking bad labels, but did not
yield better students.

\subsection{Student (Chana-S): token-level KD into LLM-300M}\label{sec:student}
The student is omniASR-LLM-300M (a 300M encoder with an LLM decoder, 1.63B parameters in total). Its loss is
$\alpha\,\mathrm{CE}(y)+(1-\alpha)\,\mathrm{KL}(p_T^{(\tau)}\Vert p_S^{(\tau)})$ over the teacher's top-8 tokens per
step, cached offline, with $\alpha=0.5$ and $\tau=1$ on gold plus drop10 silver, for 4\,000 steps (100\,s of audio per batch, learning rate $10^{-5}$), with checkpoints selected every 500 steps on the dev mean. The seed is
chosen on dev (seed 3: 9.87 vs 9.99 and 10.17), before any test look. More steps or radio data never helped unseen
scripted speech.

\subsection{Other students (Chana-M members)}
Chana-M adds students from other families, trained on the same gold data and teacher labels: two more distilled LLM-300M students (other seeds and temperatures), an LLM-1B
student distilled the same way, omniASR CTC-300M and CTC-1B, XLS-R-300M and XLS-R-1B with CTC heads, and Whisper-small and
large-v3-turbo, each 1B or smaller. None of them alone beats the distilled LLM-300M, but
their errors differ.

\subsection{Candidate pools and pairwise reranking (all classes)}\label{sec:method-pools}
For each class we pool the candidates of every model that fits its memory budget. Each LLM-ASR model contributes
16 decodes per clip (an 8-best beam list and 8 samples at temperature 0.8), and each CTC and Whisper model contributes an
8-best list. After removing duplicates, this leaves about 8 distinct candidates per clip for S and 41--56 for M and
L (Table~\ref{tab:pools}). A pairwise reranker compares the 16 candidates with the most votes, two at a time. Its
features are vote fraction and rank per member, minimum-Bayes-risk agreement, length and duration ratios,
teacher-forced log-probabilities from three distilled students, and the edit types that separate the pair
(apostrophe, \emph{h} after a stop, \emph{q}/\emph{k}, \emph{u}/\emph{o}, \emph{i}/\emph{e}, word-final \emph{n},
word boundary). It is a histogram-based gradient-boosted tree classifier (scikit-learn implementation, 300 iterations, learning rate 0.05, 31
leaves, at least 50 samples per leaf, L2 1.0), where a candidate's score is its mean win probability. It is trained on
dev with 2-fold speaker-disjoint cross-validation and frozen before the official test. In the large class, the 7B is
one member among about 50 candidates per clip. Plain voting there is 2 points worse than the 7B alone, because twelve
small models outvote it, so the reranker must know who proposed each candidate.

\noindent\textbf{Language-model and dialect features (all classes).} Each candidate also gets Quechua language-model
scores~\cite{heafield2011kenlm} (a Puno-weighted word 4-gram, a character 6-gram and a 4-gram over stems and suffixes, split by greedy stripping with a closed list of 83 Puno suffixes, trained
only on training text and cross-fitted on the reranker's speaker folds) and per-candidate rates of Puno dialect
markers: the progressive \emph{-sha-} and plural \emph{-chis} against \emph{-chka-}, \emph{-chik} and \emph{pichqa}
(Puno \emph{phishqa}), with their smoothed log-odds. Figure~\ref{fig:rrex} shows an example. They lower the dev
mean of every class (S $-0.54$, $p=0.007$; M $-0.60$, $p<0.001$; L $-0.81$) and help on our test for S ($-0.37$,
$p=0.03$) and L ($-0.24$), while our test is flat for M. Every reranker is averaged over 5 bagged runs, because its result moves by about 0.2 with its
training seed alone. Word-level scores on the span where two candidates differ and an audio head trained on minimal
pairs mined from real confusions (86\% pair accuracy) did not pass our selection rule.

\begin{table}[t]
\caption{Candidate pools: candidates per clip; dev WER, vote$\to$oracle (newsent/unseen/spont).}\label{tab:pools}
\centering\small
\begin{tabular}{llr@{\hspace{1.2em}}l}
\toprule
Class & Members & Cand. & Vote $\to$ oracle \\
\midrule
S & KD LLM-300M student & $\sim$8 & 9.78$\to$4.73 / 11.23$\to$5.41 / 8.98$\to$4.98\\
M & S + other students & 41--53 & 8.79$\to$2.21 / 10.40$\to$3.95 / 8.24$\to$4.25 \\
L & M + 7B teacher & 44--56 & 8.76$\to$2.00 / 10.40$\to$3.74 / 8.24$\to$4.04 \\
\bottomrule
\end{tabular}
\end{table}

\section{Results}\label{sec:results}
\begin{table}[t]
\caption{Systems by class, WER. Dev mean = newsent, unseen and spontaneous dev. $^\ast$Not submitted; trained on
the unseen prompts (unseen speakers only). $^\dagger$Spontaneous
references were post-edited from 7B output, likely favouring the 7B.}\label{tab:main}
\centering\small
\begin{tabular}{llrrrr}
\toprule
Class & System & Peak GB & Dev mean & Test unseen & Test spont \\
\midrule
S & KD LLM-300M, greedy & 3.7 & 10.41 & 13.09 & 9.66 \\
  & \quad + pool, reranked & 6.5 & 9.62 & 12.57 & 9.63 \\
  & \quad + LM and dialect features (Chana-S) & 6.5 & 9.08 & 12.30 & 9.24 \\
M & pool, vote & 7.8 & 9.14 & 12.57 & 8.55 \\
  & \quad reranked & 7.8 & 8.76 & 12.30 & 8.16 \\
  & \quad + LM and dialect features (Chana-M) & 7.8 & 8.16 & 12.57 & 8.09 \\
L & 7B-start alone & 18.2 & -- & 10.99 & 7.86 \\
  & \quad + pool, reranked & $\le$24 & 8.38 & 10.99 & 7.12 \\
  & \quad + LM and dialect features (Chana-L) & $\le$24 & 7.57 & 10.73 & 6.85 \\
  & final 7B alone$^\ast$ & 18.2 & -- & 10.47 & 6.85 \\
\midrule
-- & best CTC-300M (no KD) & 1.0 & & 18.59 & 10.78 \\
-- & omniASR-LLM-300M zero-shot & 3.7 & & 19.90 & 11.74 \\
-- & omniASR-LLM-7B zero-shot & 18.2 & & 20.16 & 4.00$^\dagger$ \\
\bottomrule
\end{tabular}
\end{table}

\begin{figure}[t]
\centering
\begin{tikzpicture}
\begin{axis}[ybar, bar width=5pt, height=3.3cm, width=0.78\linewidth, ymin=0, ymax=18.5, ylabel={WER},
  symbolic x coords={dev newsent,dev unseen,dev spont,test unseen,test spont}, xtick=data,
  xticklabels={{dev scr.\\newsent},{dev scr.\\unseen},{dev\\spont.},{test scr.\\unseen},{test\\spont.}},
  x tick label style={font=\scriptsize, align=center}, legend style={at={(1.03,0.5)},anchor=west,legend columns=1,font=\scriptsize},
  enlarge x limits=0.12, nodes near coords, every node near coord/.append style={font=\tiny,rotate=90,anchor=west}]
\addplot[fill=scol!60, draw=scol] coordinates {(dev newsent,8.16) (dev unseen,10.40) (dev spont,8.68) (test unseen,12.30) (test spont,9.24)};
\addplot[fill=gray!40, draw=gray] coordinates {(dev newsent,7.08) (dev unseen,8.94) (dev spont,8.46) (test unseen,12.57) (test spont,8.09)};
\addplot[fill=tcol!50, draw=tcol] coordinates {(dev newsent,6.90) (dev unseen,7.69) (dev spont,8.12) (test unseen,10.73) (test spont,6.85)};
\legend{Chana-S, Chana-M, Chana-L}
\end{axis}
\end{tikzpicture}
\caption{Submitted systems by split: scripted (scr.) new sentences and unseen sentences, and spontaneous speech. Dev values are out-of-fold for the
reranker.}\label{fig:splits}
\end{figure}
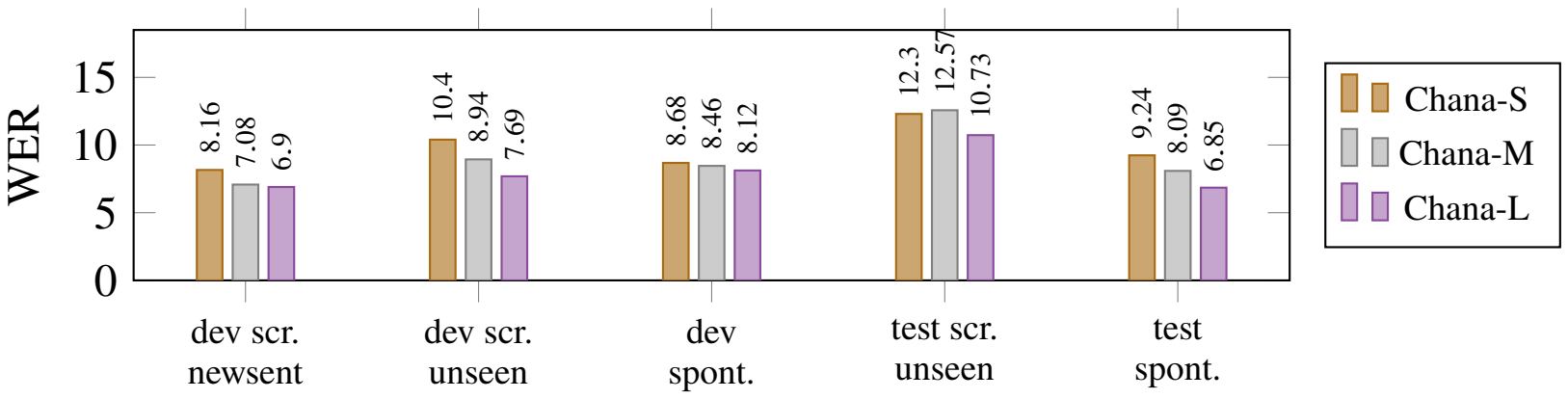

\begin{figure}[tb]
\centering
\begin{tikzpicture}[font=\footnotesize, every node/.style={inner sep=1.5pt},
  c/.style={font=\footnotesize\itshape}, s/.style={font=\scriptsize, text=black!60}]
\node[font=\footnotesize\bfseries, anchor=east] at (3.3,2.15) {reranker, no LM features};
\node[font=\footnotesize\bfseries, anchor=west] at (5.4,2.15) {+ LM features};
\foreach \y/\t/\v in {1.7/chay q'aytu \textbf{khiwita} tukuchay/0.75, 1.3/chay \textbf{qaytu} khiwiyta tukuchay/0.73,
  0.9/chay \textbf{qaytu khiwita} tukuchay/0.65, 0.5/\checkmark\ chay q'aytu khiwiyta tukuchay/0.62}
  {\node[c, anchor=east] at (2.75,\y) {\t}; \node[s, anchor=east] at (3.3,\y) {\v};}
\foreach \y/\t/\v in {1.7/chay q'aytu khiwiyta tukuchay \checkmark/0.90, 1.3/chay \textbf{qaytu} khiwiyta tukuchay/0.87,
  0.9/chay q'aytu \textbf{khiwita} tukuchay/0.67, 0.5/chay \textbf{qaytu khiwita} tukuchay/0.55}
  {\node[s, anchor=west] at (5.4,\y) {\v}; \node[c, anchor=west] at (5.95,\y) {\t};}
\draw[-{Stealth[length=1.5mm]}, thick, draw=scol] (3.4,0.5) -- (5.3,1.7);
\draw[-{Stealth[length=1.5mm]}, draw=black!35] (3.4,1.3) -- (5.3,1.3);
\draw[-{Stealth[length=1.5mm]}, draw=black!35] (3.4,1.7) -- (5.3,0.9);
\draw[-{Stealth[length=1.5mm]}, draw=black!35] (3.4,0.9) -- (5.3,0.5);
\node[font=\scriptsize, fill=rsoft, draw=rcol, rounded corners=2pt] at (4.35,0.0)
  {word LM: \emph{khiwita} $=$ \emph{khiwiyta} ($-4.06$)\qquad subword LM: \emph{khiwi +ta} $-2.09$ $<$ \emph{khiwi +y +ta} $-1.92$};
\end{tikzpicture}
\caption{Chana-S candidates for an unseen test prompt, ranked by reranker score (mean win probability) without and with
LM features. Only the subword LM separates \emph{khiwita} from \emph{khiwiyta}.}\label{fig:rrex}
\end{figure}
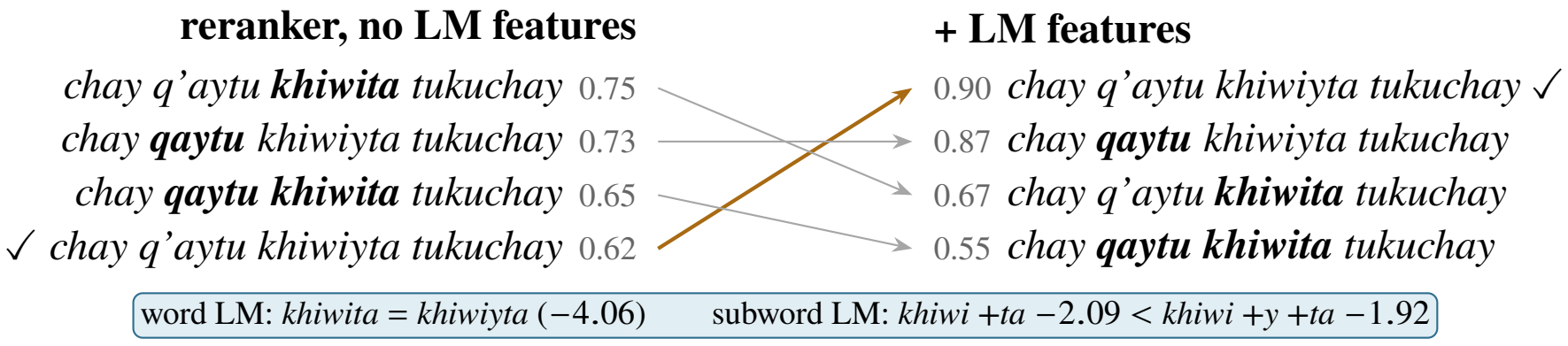

\noindent\textbf{Reranking.} Table~\ref{tab:main} and Figure~\ref{fig:splits} show each class before and after
reranking. Against majority voting over the same pool, the pairwise reranker lowers the dev mean by 0.4 (S and M)
and 0.8 (L), and the LM and dialect features (Figure~\ref{fig:rrex}) add a further 0.5--0.8, for totals of 0.9 (S, $10.00\to9.08$), 1.0 (M,
$9.14\to8.16$) and 1.6 (L, $9.13\to7.57$). On our test, the final systems improve spontaneous speech over voting in
every class (S $-0.9$, M $-0.5$, L $-1.5$) and unseen scripted speech for S and L ($-1.1$ and $-1.8$), while M stays
level. The gains are largest on new sentences and spontaneous speech, the two conditions that dominate the official
test.

\begin{figure}[t]
\centering
\resizebox{\textwidth}{!}{%
\begin{tikzpicture}[baseline=0pt]
\begin{axis}[ybar, bar width=4pt, scale only axis, height=3.2cm, width=4.0cm, ymin=0, ymax=19, ylabel={WER (dev unseen)},
  symbolic x coords={S,M,L}, xtick=data, legend style={at={(0.5,0.98)},anchor=north,legend columns=3,font=\scriptsize,draw=none,fill=none},
  nodes near coords, every node near coord/.append style={font=\tiny,rotate=90,anchor=west}, enlarge x limits=0.25,
  title={(a) headroom}, title style={font=\footnotesize}]
\addplot coordinates {(S,11.23) (M,10.40) (L,10.40)};
\addplot coordinates {(S,10.40) (M,8.94) (L,7.69)};
\addplot coordinates {(S,5.41) (M,3.95) (L,3.74)};
\legend{vote, reranked, oracle}
\end{axis}
\end{tikzpicture}\hspace{2mm}
\begin{tikzpicture}[baseline=0pt]
\begin{axis}[scale only axis, height=3.2cm, width=4.0cm, xmode=log, log basis x=2, xlabel={peak GPU memory (GB)},
  ylabel={dev mean WER}, xtick={4,8,16,24}, xticklabels={4,8,16,24}, xmin=3, xmax=32, ymin=7.2, ymax=10.8,
  title={(b) memory vs.\ WER}, title style={font=\footnotesize}, every node near coord/.append style={font=\tiny}]
\addplot[mark=*, only marks, nodes near coords, point meta=explicit symbolic] coordinates {
  (3.7,10.41) [S greedy] (6.5,9.08) [S] (7.8,9.14) [M vote] (7.8,8.16) [M] (24,7.57) [L] };
\end{axis}
\end{tikzpicture}\hspace{2mm}
\begin{tikzpicture}[baseline=0pt]
\begin{axis}[ybar stacked, bar width=8pt, scale only axis, height=3.2cm, width=3.0cm, ymin=0, ymax=7.5,
  ylabel={hours}, symbolic x coords={S,M,L}, xtick=data, enlarge x limits=0.3,
  legend style={at={(0.03,0.97)},anchor=north west,legend columns=1,font=\scriptsize,draw=none,fill=none},
  title={(c) official-test time}, title style={font=\footnotesize}]
\addplot[fill=gray!50] coordinates {(S,1.3) (M,3.4) (L,4.0)};
\addplot[fill=rsoft, draw=rcol] coordinates {(S,0) (M,1.4) (L,1.4)};
\legend{decode, rescore}
\end{axis}
\end{tikzpicture}}
\caption{(a) Unseen dev scripted WER per class: majority vote, pairwise reranker and oracle choice from the same
pool, with LM and dialect features. (b) Dev mean against peak inference memory, where S, M and L are the reranked pools. (c) Time for the 0.99\,h official test on one A10G: decoding and the reranker's teacher-forced rescoring (included in S's decode time).}\label{fig:headroom}
\end{figure}
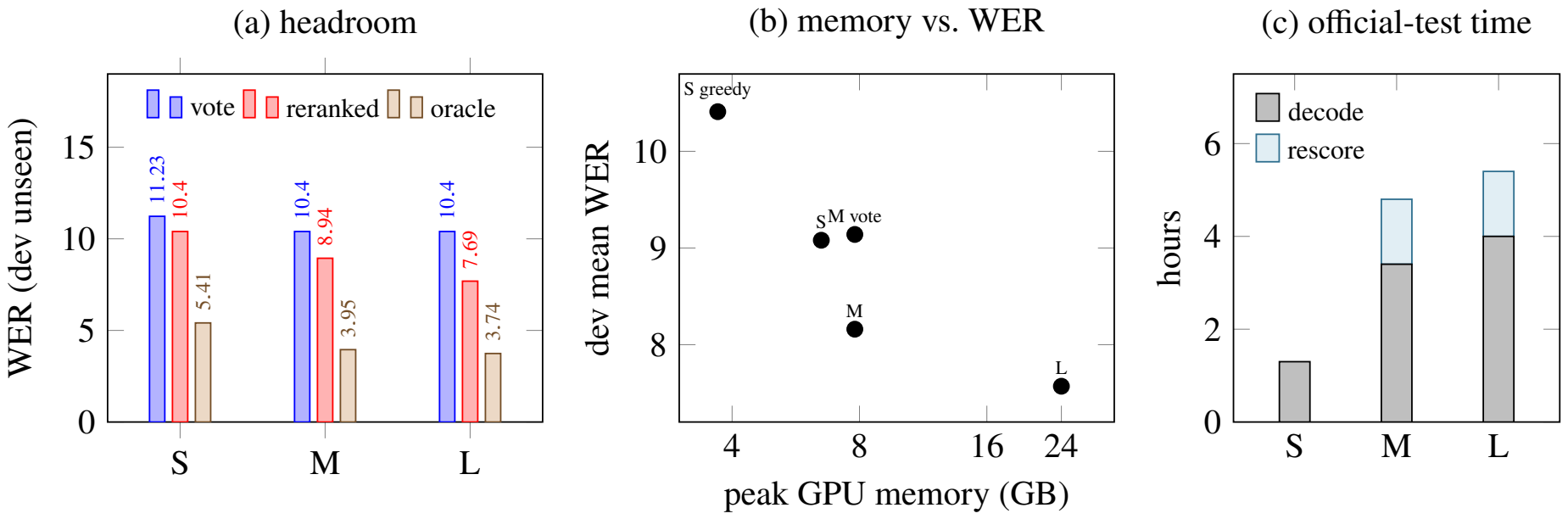

\noindent\textbf{Headroom and cost.} Figure~\ref{fig:headroom} puts accuracy next to its price. Panel (a) shows that the
reranker recovers 14\% (S), 23\% (M) and 41\% (L) of the gap between voting and the oracle on unseen dev, and the
remaining 4--5 points are in the lists but not found. Panel (b) shows diminishing returns in memory: going from 3.7
to 7.8\,GB takes the dev mean from 10.4 to 8.2, while tripling memory again for the 7B buys a further 0.6. Panel (c) shows that time is the main cost of pooling: including rescoring, Chana-M fits the same 8\,GB GPU as
Chana-S but takes 4.8 instead of 1.3\,h on the official test (3.7 times as long), and Chana-L, with the 7B, 5.4\,h,
only 13\% longer than Chana-M.

\noindent\textbf{Distillation.} At equal data, token-level KD beats cross-entropy on unseen scripted test speech:
13.79 WER on average over three KD seeds (13.09--14.92; CER 2.60 and 2.85 for seeds 1--2) against 16.10 over two cross-entropy seeds
(15.97 and 16.23; CER 3.07 and 3.13), so every KD seed beats both controls. On spontaneous test the gain is smaller
(9.28 vs 9.67 on average). The student scores 10.19 on seen and 13.09 on unseen test sentences, and we encourage
reporting this memorisation gap. KD seeds vary by up to 1.8 on unseen test, so we select on dev.

\noindent\textbf{Official results.} Table~\ref{tab:official} gives the official leaderboard~\cite{sharedtask2026}. Chana-L,
Chana-M and Chana-S rank first, second and fourth. The strongest organiser baseline, the zero-shot omniASR-LLM-7B, scores 18.81,
and the organisers' XLS-R with continued pre-training 27.42. The class order matches our held-out test, but spontaneous
speech is now the harder domain (Chana-L: 13.14 vs 10.08 scripted; 6.85 vs 10.47 on our test), as for the zero-shot
7B (17.66 vs 4.00 on our spontaneous test; see the caveat on our references in Section~\ref{sec:discussion}). The
test metadata~\cite{sharedtask2026} explains part of this: every spontaneous clip comes from speakers in their
sixties, absent from our training data. Spontaneous speech is also 60\% of the female test audio but half of the
male, which explains much of the female gap that most systems show. Chana-S loses most there (0.7 behind Chana-L on
scripted, 2.5 on spontaneous), while Chana-M has our best scripted WER (9.89).

\begin{table}[t]
\caption{Official results~\cite{sharedtask2026}, WER and CER (\%) on the 659-clip test: our systems, with
their leaderboard rank, and the organisers' baselines. Scripted/spont.\ and female/male are WER.}\label{tab:official}
\centering\small
\begin{tabular}{rlrrrrrr}
\toprule
Rank & System & WER & CER & Scripted & Spont. & Female & Male \\
\midrule
1 & Chana-L (ours) & \textbf{11.93} & \textbf{2.57} & 10.08 & \textbf{13.14} & \textbf{12.29} & 10.79 \\
2 & Chana-M (ours) & 12.11 & 2.64 & \textbf{9.89} & 13.57 & 12.84 & \textbf{9.83} \\
4 & Chana-S (ours) & 13.73 & 2.94 & 10.80 & 15.66 & 14.47 & 11.43 \\
\midrule
& omniASR-LLM-7B zero-shot (baseline) & 18.81 & 3.50 & 20.56 & 17.66 & 17.52 & 22.86 \\
& XLS-R CPT, gold + silver (baseline) & 27.42 & 5.42 & 21.15 & 31.53 & 28.05 & 25.43 \\
\bottomrule
\end{tabular}
\end{table}

\section{Additional Experiments (Not in the Submissions)}\label{sec:newdata}

\noindent\textbf{Radio and YouTube collection.} We recorded Puno broadcasts (Onda Azul, Pachamama Radio, TV Per\'u
\~Nuqanchik) and collected Quechua tales from YouTube. We segment whole recordings ourselves and filter them (69\,h raw, 12.9\,h Quechua by language ID, 8.6\,h kept): file hashes, language
ID~\cite{pratap2024mms}, teacher labels with drop10, audio fingerprints against repeats such as
advertisements~\cite{haitsma2002fingerprint}, text cues, and speaker embeddings~\cite{desplanques2020ecapa} against
every dev, test and official-test voice. With earlier batches this gives 20.5\,h of radio-domain silver, which improves
two radio test sets but not our held-out sets.

\noindent\textbf{Other corpora.} We also tried the Onda Azul (Puno radio) part of Siminchik~\cite{cardenas2018siminchik},
after fixing an encoding bug that had blanked \~n and accents in 640 of 1\,505 transcripts. Its human transcripts hurt
an independent radio set (+4.0 WER for a CTC-300M) because of their spelling, while teacher labels on the same clips
help ($-2.1$), but neither improves our scripted or spontaneous sets.

\noindent\textbf{Quality-estimated silver.} The audio head of Section~\ref{sec:method-pools} predicts the WER of teacher
labels better than teacher--CTC disagreement (Spearman 0.40 vs 0.24 on dev and test). Keeping the radio silver it
scores best (75\%) helps neither spontaneous nor unseen scripted speech.

\noindent\textbf{Morphological augmentation.} A third of the remaining scripted errors (34\% for the 7B, 37\% for Chana-L)
are one-suffix slips on the right stem, and \emph{-n} alone is a quarter of them (\emph{mana}/\emph{manan}). Following
\cite{pocco-oncevay-2026-robustness}, we generated about 50k one-change morphological variants of training sentences
with LLMs (about US\$6.5), keeping forms on which two models agree. They did not help as reranker LM features, as a
minimal-pair classifier, inside beam search, or as text-only decoder training: they contain under 2\% of the missing
reference forms, and no use changed WER significantly.

\noindent\textbf{Selection beyond the reranker.} None of these beat the submitted rerankers: training them on 712
more held-out clips ($+0.04$ to $+0.15$); a wider 7B beam (16), which raises the oracle but not the reranked result;
word- or stem/suffix-unit ROVER and word- or character-level MBR, plain or weighted. Retraining the student on silver
targets reranked from 7B decodes (27.6\% of labels changed) helps spontaneous test speech ($-0.42$) but hurts unseen
scripted sentences ($+1.83$).

\section{Discussion}\label{sec:discussion}
\noindent\textbf{What transfers.} Distillation transfers most of the teacher's gain on new sentences, and reranking adds a
consistent gain in every class. New scripted sentences stay hardest. Most remaining errors are 1--3 characters apart, as
in these student errors on our test (reference$\to$output): ejectives and aspirates (\emph{tiqniykita}$\to$\emph{t'iqniykita}), the suffix
\emph{-n} (\emph{manan}$\to$\emph{mana}) and word boundaries (\emph{p'unchayhina}$\to$\emph{p'unchay hina}), plus loans and names
(\emph{laycacota}$\to$\emph{tayka kuta}). 1--2\% are spellings the references themselves vary.

\noindent\textbf{WER and CER.} Because Puno Quechua is agglutinative, one wrong suffix costs a whole long word but
only one or two characters: every system on the official leaderboard~\cite{sharedtask2026} has a WER 4--5.5 times its CER, and substitutions make up 80--84\% of word errors. A third of our scripted
errors are one-suffix slips on the right stem, so WER overstates how far outputs are from the reference. Still,
character-level MBR and ROVER did not beat the word-level reranker (Section~\ref{sec:newdata}).

\noindent\textbf{Spelling and word boundaries.} The spontaneous references follow the speaker's or transcriber's habits:
the same word appears as \emph{huk} or \emph{huq} and \emph{iskay} or \emph{ishkay}, and the same unit as
\emph{runa simi} or \emph{runasimi}, \emph{yachachiq hina} or \emph{yachachiqhina}. The mix also differs by split: \emph{huk}
against \emph{huq} is 29 to 108 in our training gold, 17 to 4 in dev and 2 to 30 in test. The teacher learns the
majority forms, so on dev spontaneous about 2.8 of its WER points are spelling rather than recognition errors.
On test spontaneous, its errors include compounds joined or split (\emph{runa masiykuna}$\to$\emph{runamasiykuna},
\emph{yachaywasi}$\to$\emph{yachay wasi}) and Spanish loans spelled either way
(\emph{arikipa}$\to$\emph{arequipa}, \emph{campopiqa}$\to$\emph{kampupiqa}).
We submitted outputs as decoded, without rewriting.

\noindent\textbf{Limitations.} Spontaneous references were post-edited from 7B output (zero-shot 7B: 4.00 on test spontaneous),
which may favour the 7B family. On our test, this bias could explain the small spontaneous gain of distillation (0.4) and part of the 7B's spontaneous lead, but
not the distillation gain on unseen scripted speech (2.3), whose references are the written prompts. On the official test (Table~\ref{tab:official}), whose references are independent of our models, the class order is the same. Our test sets are
small: differences below about 0.5 are rarely significant per split.

\section{Conclusion}
We built Puno Quechua ASR around a simple idea: one strong model teaches, small models learn and vote. A 7B
LLM-ASR teacher adapted with LoRA on gold transcripts only labels extra audio, a 300M student distilled from its
token distributions runs in 3.7\,GB, and in each memory class a pairwise reranker with Quechua and Puno-dialect
features picks among the candidates of every model that fits. One recipe thus serves GPUs from 4 to 24\,GB, with
gains at every size.

In future work, we will target the 4--5 WER points of oracle headroom that every class leaves. Many misses are
one-suffix slips where the speaker reduced what the written prompt keeps. Scoring that slot in context or
native-speaker judgments of such pairs, used for selection or as post-training preferences, could address them. We also plan to extend the recipe to other
Quechua varieties, to compress the student further for smaller devices, and to study what a distilled student
loses to its teacher on unseen speakers and speaking styles.

\raggedbottom
\begin{credits}
\subsubsection{\ackname} We thank the Chana Station for Language Sciences and Interculturality and IA-PUCP
for (GPU) resources, and relatives of some authors for validating intermediate outputs.
\par\noindent\textbf{Use of AI.}\hspace{0.5em}We used an LLM to help draft and post-edit the text and to write and run analysis and plotting scripts.
The research is the authors' own: the method, the experiments, the analyses and the conclusions were
conceived, directed and verified by the authors, who are responsible for it.\par
\end{credits}

\bibliographystyle{splncs04}
\bibliography{refs}
\end{document}